\documentclass[10pt,twocolumn,letterpaper]{article}

\usepackage{wacv}              
\usepackage[accsupp]{axessibility}
\usepackage{booktabs}
\usepackage{multirow}

\newcommand{\figref}[1]{Fig.~\ref{#1}}
\newcommand{\secref}[1]{Sec.~\ref{#1}}
\newcommand{\tabref}[1]{Tab.~\ref{#1}}

\definecolor{wacvblue}{rgb}{0.21,0.49,0.74}
\usepackage[pagebackref,breaklinks,colorlinks,allcolors=wacvblue]{hyperref}

\def\wacvPaperID{1799} 
\def\confName{WACV}
\def\confYear{2027}

\title{Anytime Non-Line-of-Sight Radar Imaging with Complex-Valued Selective State-Space Models}

\author{
Jinhyeok Park \quad
Han Cho \quad
Apurba Prasad Padhy \quad
Saibal Mukhopadhyay\\
Georgia Institute of Technology\\
Atlanta, GA, USA\\
{\tt\small 
\{jpark3263, hcho, apadhy9, smukhopadhyay6\}@gatech.edu}
}

\begin{document}
\maketitle







\begin{abstract}
Radar penetrates optically opaque materials, making it attractive for through-obstruction perception in time-critical settings. But radar resolution scales with aperture, so high-resolution reconstruction is slow, needing a large accumulated aperture or minutes of offline optimization. We argue that what time-critical settings need is a usable reconstruction first, from as few frames and as low latency as possible. Therefore, we recast non-line-of-sight radar imaging as a streaming, anytime task by leveraging a state-space model (SSM) that processes per-frame measurements sequentially and emits a surface estimate as data arrives. The SSM architecture gives agility: our model saturates its own quality from $2\%$ of the aperture at millisecond processing latency, an end-to-end time under a minute against tens of minutes for the offline state of the art. A complex-valued transition $A{=}-\exp(a){+}j\omega$ gives fidelity. On $44$ real occluded objects, we reach quality competitive with the offline state of the art ($0.70$ vs.\ $0.73$ F-score) at over an order of magnitude lower end-to-end time. 

\end{abstract}    
\section{Introduction}
\label{sec:intro}

Radio-frequency signals penetrate many optically opaque materials, allowing radar to
recover information about objects behind walls and occluders that cameras and LiDAR
cannot perceive~\cite{adib_seethrough, adib_rfcapture, zhao_rfpose, amin_ttw}. This ability to see
through obstructions has motivated a wide range of applications, from search-and-rescue
and disaster response to security screening and robotic manipulation of hidden
objects~\cite{boroushaki_rfgrasp, amin_ttw}.

A fundamental limitation of radar, however, is that spatial resolution scales with the
size of the antenna aperture. To obtain high-resolution imagery from a physically small
sensor, a large aperture must be synthesized by combining many measurements collected
along the sensor's trajectory. A large body of work has pursued increasingly capable
reconstruction methods along these lines: classical synthetic-aperture integration that
coherently combines frames through reflection geometry~\cite{moreira_sar, dodds_mmnorm} and
compressed sensing~\cite{potter_cs}, diffusion models that hallucinate unobserved content as a
generative prior~\cite{ho_ddpm, dodds_waveformer}, and learned encoder--decoders that map
undersampled measurements directly to images~\cite{ronneberger_unet, guan_hawkeye, prabhakara_radarhd}.

\begin{figure}
\centering
\includegraphics[width=72mm]{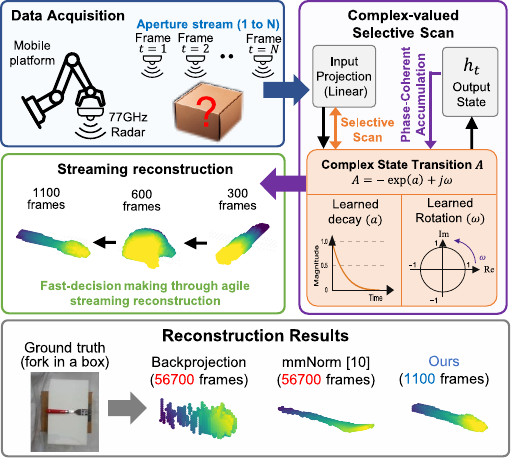}
\caption{\textbf{Overview.} Raw complex radar measurements arrive sequentially as the sensor scans the aperture. A complex-valued selective SSM integrates them while preserving phase coherence across frames, enabling causal, anytime reconstruction of the occluded scene from far fewer frames than the state of the art.}
\label{fig1}
\vspace{-0.3cm}
\end{figure}

These methods share two properties. First, they are designed to maximize the fidelity of
the final reconstruction. Second, reaching that reconstruction is slow: it
requires either a large accumulated aperture or many iterations of an expensive
generative process. We argue that, for time-critical settings, this is the wrong first
objective. In time-critical settings, search-and-rescue triage being one example, an operator needs a usable reconstruction quickly, from the first measurements, rather than a high-resolution one minutes later. We therefore study the step before high-resolution reconstruction: producing, from as few measurement frames as possible
and as early as possible, a coarse but reliable surface estimate of the occluded object. A
framework that delivers this is anytime in the budgeted-inference sense~\cite{huang_msdnet}, usable at any aperture budget, with high-resolution refinement left as a deliberate, later step.

Producing a usable reconstruction while measurements are still arriving calls for a model that processes the aperture as a stream rather than waiting for it to complete. State-space
models (SSMs), building on the HiPPO~\cite{gu_hippo} memory framework and realized as S4, S4D, S5, and Mamba~\cite{gu_s4, gu_s4d, smith_s5, gu_mamba}, have recently emerged as efficient sequence models well suited to such streaming computation.
Mamba, the most widely adopted SSM, adds an input-dependent selective scan but
restricts its state transition to real values for hardware efficiency~\cite{gu_mamba, dao_mamba2}.
Radar measurements, however, are inherently complex: as the sensor moves, the phase of
each reflection rotates coherently across aperture positions, and this phase
progression is precisely what coherent integration exploits to localize a scatterer~\cite{moreira_sar}.
A real-valued transition collapses this rotation into pure decay, so the phase
progression must be represented indirectly across channels rather than accumulated
coherently as frames arrive.

In this paper, we introduce a complex-valued selective SSM that preserves this phase coherence while retaining
the streaming, constant-per-frame nature of SSMs. We parameterize the state-transition
as $A = -\exp(a) + j\omega$, which factors into a learned decay envelope and a phase
rotation; the rotation lets each state channel track the phase progression induced by
sensor motion, so that coherent information accumulates across frames rather than
washing out. These are two separable contributions: the streaming, anytime formulation reaches a usable reconstruction from far fewer frames than other baselines, and on top of it the complex transition raises fidelity above an identical real-valued SSM. We validate on the MITO/mmNorm dataset~\cite{dodds_mito, dodds_mmnorm}, a real radar mounted on a robotic arm is moved over a planar aperture to image diverse everyday objects placed inside boxes, in both line-of-sight and non-line-of-sight (NLOS) conditions. 


Our contributions are:
\begin{itemize}
  \item We reframe NLOS radar imaging around agility: recovering a usable surface from
  as few aperture frames, and as low latency as possible, formalized as an anytime task.
  \item To our knowledge this is the first complex-valued selective SSM applied to NLOS radar
  imaging: we parameterize the transition as $A=-\exp(a)+j\omega$ so the recurrence preserves radar
  phase coherence, and isolate this phase-coherent transition as the source of the gain over a
  matched real-valued SSM.
  \item On 44 real NLOS objects, preserving phase improves
  reconstruction over a parameter-matched real-valued SSM, and the mean F-score over all objects reaches $F{\geq}0.6$ from $1\%$ of the aperture, a level back-projection
  attains only with the full scan and the optimization-based state of the art from half of it.
\end{itemize}

\section{Related Work}
\label{sec:related}

\noindent\textbf{Radar imaging.} Synthetic aperture radar forms an image by coherently combining echoes collected along the sensor's path, using the phase of each reflection to focus
scatterers~\cite{moreira_sar}. The classical backprojection algorithm (BPA) inverts these measurements
directly, but cannot fill in what was not measured, so its quality drops quickly when the
aperture is sparse~\cite{desai_bpa}. Recent work improves this in two ways. Model-based methods exploit signal priors and
reflection geometry, from compressed sensing~\cite{potter_cs, TRS} and surface-aware mmWave
reconstruction~\cite{dodds_mmnorm} to neural implicit fits against physics-based RF
rendering at hours per scene~\cite{lu_geraf, lu_geraf2}, where GeRaF~2.0~\cite{lu_geraf2}
addresses the same box-occluded setting as ours. Learning-based methods predict missing
structure with CNNs~\cite{ronneberger_unet}, diffusion priors~\cite{ho_ddpm}, or generative
shape completion~\cite{dodds_waveformer}.
All of these wait for the full acquisition and aim for the most detailed final image. We
instead study amortized, causal inference from a streaming aperture prefix and ask how few
frames are enough for an early, reliable reconstruction.

\noindent\textbf{Complex-valued networks and SSMs.}
Complex representations are well established for phase-sensitive sequence modeling: deep complex
networks introduced complex-valued layers~\cite{trabelsi_complex}, and structured SSMs (S4, S4D, the
linear recurrent unit) place complex eigenvalues in the state matrix, whose imaginary part induces
oscillation~\cite{gu_s4, gu_s4d, orvieto_lru}. Later work makes this oscillatory structure explicit~\cite{rusch_linoss},
Mamba-3~\cite{mamba3} realizes an efficient complex selective recurrence, and complex
parameterizations are provably more expressive than real ones~\cite{ranmilo_complex}. Mamba
and Mamba-2 themselves restrict the transition to real values for hardware
efficiency~\cite{gu_mamba, dao_mamba2}. Complex and oscillatory selective dynamics are therefore
established in the sequence-modeling literature~\cite{gu_s4d, orvieto_lru, rusch_linoss, mamba3};
our contribution is not the mathematical form but its radar-specific instantiation and physical
validation: we show that the recurrence tracks the phase progression induced by sensor motion,
and we validate that this phase tracking is the operative mechanism for anytime NLOS imaging
through an aperture phase-ramp analysis and a phase-scrambling ablation, a setting prior
complex-SSM work does not consider.

\section{Methodology}
\label{sec:architecture2}

\subsection{Preliminaries: Selective State Space Models}
\label{sec:prelim}
An SSM maps a scalar input $x(t) \in \mathbb{R}$ to an output $y(t)$ through a latent state $h(t) \in \mathbb{C}^N$:
\begin{align}
    h'(t) &= A\, h(t) + B\, x(t), \label{eq:ssm_cont_state}\\
    y(t)  &= C\, h(t) + D\, x(t), \label{eq:ssm_cont_out}
\end{align}
with state transition $A \in \mathbb{C}^{N \times N}$, input and output projections $B,C$, and feedthrough $D$. S4~\cite{gu_s4}, building on the HiPPO memory framework~\cite{gu_hippo}, discretizes with a learnable step $\Delta>0$ by zero-order hold, $\bar{A}=\exp(\Delta A)$, giving $h_t = \bar{A}\,h_{t-1} + \bar{B}\,x_t$. S4D~\cite{gu_s4d} and S5~\cite{smith_s5} make $A$ diagonal, $A=\mathrm{diag}(A_1,\dots,A_N)$ with $A_i\in\mathbb{C}$, decoupling the $N$ channels. Mamba~\cite{gu_mamba, dao_mamba2} makes $B_t$, $C_t$, $\Delta_t$ functions of the current input, so the model selectively retains or discards information at each step:
\begin{equation}\label{eq:selective}
    h_t = \bar{A}_t\, h_{t-1} + \Delta_t B_t\, x_t, \quad
    y_t = C_t\, h_t + D\, x_t,
\end{equation}
where $\bar{A}_t = \exp(\Delta_t A)$. Our contribution modifies only this transition, leaving $B_t$, $C_t$, $\Delta_t$ untouched; the next section explains why a real-valued $\bar{A}_t$ is wrong for radar phase and how a complex one fixes it.

\subsection{Complex-valued selective SSM}
\label{sec:complex_ssm}

\begin{figure}
\centering
\includegraphics[width=90mm]{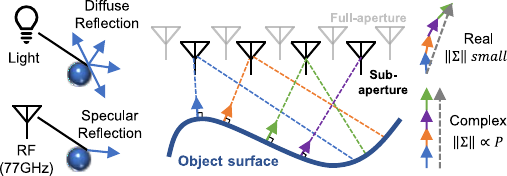}
\caption{\textbf{Specular reflection encodes surface geometry.} The direction of each RF return constrains the local orientation of the reflecting surface; \secref{sec:why_phase} details how the phase progression across frames is integrated.}
\label{fig:specular}
\end{figure}

Radar reflections at millimeter wavelengths are largely specular: each antenna position receives a strong return only from surface patches whose normal points back toward it~\cite{dodds_mmnorm, guan_hawkeye} (\figref{fig:specular}), and as the sensor translates the reflected phase rotates with the changing round-trip path. \secref{sec:why_phase} analyzes how this phase progression localizes the surface and how the recurrence can integrate it; here we state the parameterization.

\begin{figure*}
\centering
\includegraphics[width=175mm]{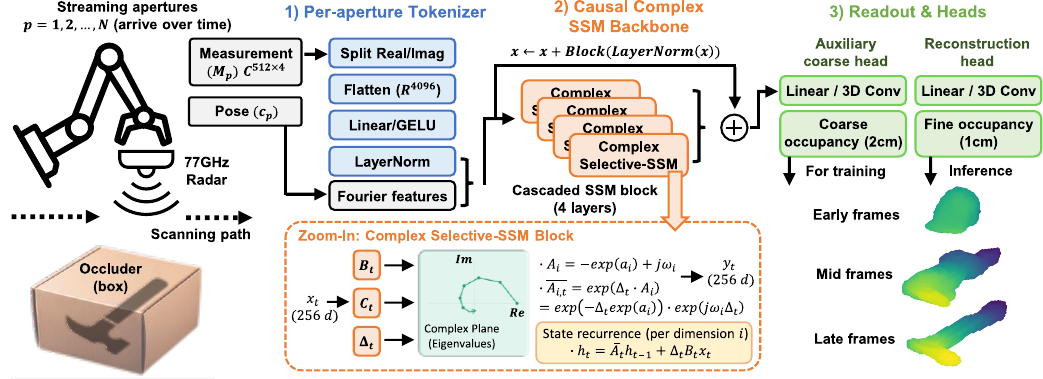}
\caption{\textbf{Architecture.} Per-aperture complex measurements $M_p$ and sensor poses $c_p$ are tokenized and mean-pooled into contiguous streaming bins, then processed by a stack of $4$ causal complex selective-SSM blocks whose transition factors into a decay envelope and a phase rotation. At any checkpoint the causal state is decoded into occupancy: a fine reconstruction head ($1\,$cm) gives the output surface at inference, while an auxiliary coarse head ($2\,$cm) adds coarse-to-fine supervision during training. Decoding at successive checkpoints yields an anytime surface estimate that sharpens as more apertures arrive.}
\label{fig:arch}
\vspace{-0.3cm}
\end{figure*}

In \eqref{eq:selective} a real, negative $A$ discretizes to $\bar{A}_t = \exp\!\big(-\Delta_t \exp(a)\big) \in (0,1)$, a pure decay: within a channel, the state can only forget at an input-dependent rate. We instead retain the diagonal selective recurrence of \eqref{eq:selective} but place a complex transition on each state channel, in the spirit of the oscillatory complex eigenvalues used by structured SSMs~\cite{gu_s4d, smith_s5, orvieto_lru, rusch_linoss, mamba3}:
\begin{equation}\label{eq:complex_A}
  A_i = -\exp(a_i) + j\,\omega_i, \qquad a_i,\,\omega_i \in \mathbb{R},
\end{equation}
so that its discretization factorizes into a decay envelope and a rotation,
\begin{equation}\label{eq:complex_Abar}
  \bar{A}_{i,t} = \exp(\Delta_t A_i)
  = \underbrace{\exp\!\big(-\Delta_t \exp(a_i)\big)}_{\text{magnitude (memory)}}\;
    \underbrace{\exp\!\big(j\,\Delta_t \omega_i\big)}_{\text{phase (rotation)}}.
\end{equation}
Each channel is thus a damped oscillator: $|\bar{A}_{i,t}| \in (0,1)$ sets how long it remembers, while $\arg(\bar{A}_{i,t}) = \Delta_t \omega_i$ advances its phase by an input-modulated angle each step. Carried in the complex domain, the state can track the phase rotation from sensor motion and accumulate returns coherently across frames; we make this quantitative in the coherent-integration analysis in \secref{sec:why_phase}. The readout takes the real part of the state, $y_t = 2\,\mathrm{Re}(C_t h_t) + D x_t$. \figref{fig:arch} shows how this recurrence sits inside the streaming pipeline.

\subsection{Model architecture}
\label{sec:full_arch}


\figref{fig:arch} shows the full pipeline; we detail each stage below.

\paragraph{Input and terminology.} A scan is a stream of about $57$k measurement frames in acquisition order, collected as a $77$\,GHz radar translates over a planar aperture~\cite{dodds_mito}. We fix four terms used throughout. A \textit{frame} is the measurement at one aperture position: a complex measurement $M_p \in \mathbb{C}^{S \times R}$, with $S{=}512$ frequency samples per chirp and $R{=}4$ receive antennas, together with the $3$D sensor position $c_p \in \mathbb{R}^3$. A \textit{streaming bin} is one of $L{=}256$ contiguous groups of about $220$ consecutive frames, and bins are the SSM's sequence positions. An \textit{aperture checkpoint} is one of $K{=}13$ designated bins, spanning $1$ to $100\%$ of the trajectory, at which the state is decoded, and a \textit{readout} is one such decoding into an occupancy volume.

\paragraph{Tokenizer.} We embed each aperture (frame) independently. The complex measurement is split into real and imaginary parts and flattened to $\mathbb{R}^{2SR}$, then mapped by a Linear--GELU--LayerNorm block to a $256$-d measurement embedding; the sensor position is encoded with sinusoidal Fourier features~\cite{tancik_fourier} and projected to a $64$-d pose embedding; the two are concatenated and fused by a linear layer into a $d{=}256$ token. Because consecutive apertures are spaced on the order of $\lambda/4$, averaging raw complex returns would cancel their phase; we therefore mean-pool the embedded tokens within contiguous streaming bins, producing a sequence of $L$ bin tokens that preserves the downstream information while bounding sequence length.

\paragraph{Backbone.} The token sequence is layer-normalized and passed through a stack of $4$ complex selective-SSM blocks (model width $d{=}256$, state size $N{=}8$, causal), each applied with a pre-norm residual connection $x \leftarrow x + \mathrm{Block}(\mathrm{LN}(x))$. Causality is essential to the streaming objective: the state after bin $k$ depends only on bins $\le k$, so a readout at any bin reflects exactly the apertures observed so far and nothing later.

\paragraph{Anytime readout and heads.} At chosen checkpoint bins we decode the current state into occupancy with a fine reconstruction head ($1\,$cm voxels)~\cite{mescheder_onet}; an auxiliary coarse head ($2\,$cm voxels) adds coarse-to-fine supervision during training and is unused at inference. Each head expands the readout token, reshapes it into a small $3$D seed volume, upsamples it to the scene grid, and applies a $3$D convolutional decoder to predict per-voxel occupancy logits; thresholding and taking occupied centers gives the surface point cloud at that frame budget. Each checkpoint is re-decoded from the current state rather than edited incrementally, since the recurrence \eqref{eq:complex_Abar} multiplicatively gates the prior state, so a later readout can reshape the geometry wholesale. The finite state is therefore the only bound on representable detail, which is why quality converges within a small fraction of the aperture and then saturates.

\subsection{Surface-focused training}
\label{sec:training}

The supervision target is deliberately thin. Rather than a solid volume, we regress the visible-surface shell: the set of voxels pierced by the line-of-sight depth map, one voxel thick and never volumetrically filled. This makes the learning problem honest, the network is asked for the surface it could in principle observe, not a hallucinated solid, but it also makes the target extremely sparse, with occupied voxels outnumbered by empty ones by orders of magnitude.

\paragraph{Anytime (deep) supervision.} We do not train only on the full aperture. At every checkpoint bin we read out the state and apply the loss, so a single network is optimized to emit a usable occupancy at all aperture budgets~\cite{lee_dsn}. Anytime behaviour is therefore a trained property, not a fortunate side effect: the per-checkpoint losses are averaged over the $K$ checkpoints, $\mathcal{L} = \tfrac{1}{K}\sum_{k} \mathcal{L}_k$, for both the coarse and reconstruction heads.

\paragraph{Class-balanced surface loss.} Against such a sparse shell, an unweighted cross-entropy collapses to predicting ``empty everywhere.'' Each head's per-checkpoint loss therefore combines a positive-weighted binary cross-entropy with a soft Dice term~\cite{milletari_vnet},
\begin{equation}\label{eq:occ_loss}
  \mathcal{L}_k = \mathrm{BCE}_{w^+}(\hat{o}_k, o^\star) + \mathrm{Dice}(\hat{o}_k, o^\star),
\end{equation}
where the BCE up-weights occupied voxels ($w^+$ larger for the finer reconstruction head than for the coarse head, reflecting its sparser shell) and the overlap-based Dice term is insensitive to the empty-voxel majority. The network is trained end-to-end and the real-valued SSM which is used for comparison uses the identical target, loss, schedule, and parameter count, differing only in that $\omega$ is frozen at zero, so the comparison reflects the transition alone.

\subsection{Coherent integration inside the recurrence}
\label{sec:why_phase}

Equation~\eqref{eq:complex_Abar} factors each channel into a per-step memory
$\rho\equiv|\bar{A}_{i,t}|=\exp(-\Delta_t e^{a_i})\in(0,1)$ and a per-step rotation
$\theta\equiv\arg(\bar{A}_{i,t})=\Delta_t\omega_i$. We now make quantitative why this rotation is
precisely what lets the surface be recovered from few apertures. The mechanism is clearest for a single scatterer; multiple scatterers superpose linearly and each state channel can lock onto a distinct ramp.

\paragraph{The aperture phase ramp.} Consider a point scatterer at range $r_0$. As the sensor scans
aperture positions $p=1,\dots,P$, the de-chirped single-bin return is
\begin{equation}
  s_p = \alpha\, e^{j\phi_p}, \qquad
  \phi_p = \phi_0 + p\,\Delta\phi,
  \label{eq:scatterer}
\end{equation}
where $\alpha$ is the complex reflectivity and $\phi_p$ is the round-trip phase $\tfrac{4\pi}{\lambda}r_p$~\cite{cumming_sar},
which to first order in a constant-velocity scan advances linearly at a rate
$\Delta\phi=\tfrac{4\pi}{\lambda}\,\delta r$ set by the per-frame path change $\delta r$. This ramp
$\Delta\phi$ is the cue that encodes where the scatterer lies; over the short window below we treat
$\rho,\theta$ as constant for clarity.

\paragraph{A real recurrence cannot exploit the ramp within a channel.} With $\omega{=}0$ the transition is a real gate
$\bar{A}=\rho\in(0,1)$, so unrolling the recurrence gives
\begin{equation}
  h_P^{\text{real}} = \sum_{p=1}^{P}\rho^{\,P-p}s_p
  = \alpha\sum_{p=1}^{P}\rho^{\,P-p} e^{j\,p\Delta\phi}.
  \label{eq:real-acc}
\end{equation}
A real gate cannot rotate the carried state, so within a channel the phasors $e^{jp\Delta\phi}$ are
summed while still misaligned and partly cancel:
$\bigl|\sum_p\rho^{P-p}e^{jp\Delta\phi}\bigr|\ll\sum_p\rho^{P-p}$. Inside a single recurrent channel
the ramp that localizes the surface therefore washes out; recovering it would have to happen
indirectly, across channels and layers.

\paragraph{A complex recurrence locks onto the ramp.} With $\omega\neq0$ the transition is
$\bar{A}=\rho\,e^{j\theta}$, so the state rotates by $\theta$ at each step, and this rotation can be matched to the scatterer ramp. Unrolling,

\begin{equation}
\begin{split}
h_P^{\text{cplx}}
&= \alpha\sum_{p=1}^{P}\rho^{\,P-p}
   e^{j[\,p\Delta\phi+(P-p)\theta\,]} \\
&\xrightarrow[\theta\to\Delta\phi]{}
   \alpha\, e^{jP\Delta\phi}
   \sum_{p=1}^{P}\rho^{\,P-p},
\end{split}
\label{eq:cplx-acc}
\end{equation}

since at $\theta{=}\Delta\phi$ the $p$-dependent part of the exponent cancels and every term adds in phase.
The magnitude $|h_P^{\text{cplx}}|$ then grows coherently, up to $P|\alpha|$ as $\rho\to1$. This is a
matched filter realized inside the recurrence: the rotation plays the role of the phase reference that
synthetic-aperture focusing applies explicitly~\cite{moreira_sar, richards_radar}, but here within a causal, constant-time
state update.

\paragraph{Few-frame consequence.} Under independent per-frame noise of level $\sigma$, the coherent sum
lifts the signal $\propto P$ while noise grows only $\propto\sqrt{P}$, an $\mathrm{SNR}\propto\sqrt{P}$~\cite{richards_radar, cumming_sar} that
accrues from the very first frames. The incoherent real sum has no such alignment: its signal grows only
$\propto\sqrt{P}$ as well, so its SNR stays essentially flat. Coherent accumulation thus extracts more
surface signal per frame than magnitude-only pooling, saturating once the decay envelope caps the geometric
sum.

\paragraph{Where the adaptivity comes from.} A coherent sum needs the per-step angle to track the ramp
($\theta$ close to $\Delta\phi$), but we do not rely on the network learning scatterer-specific
frequencies: the rates $\omega$ remain essentially at their
structured oscillator-bank initialization~\cite{orvieto_lru, rusch_linoss, mamba3}, so the ablation
isolates the presence of rotation, not its tuning. Adaptivity comes instead from
the selective step: since $\theta=\Delta_t\,\omega$ with $\Delta_t$ input-dependent, the gate retimes the
bank frame by frame, tracking a non-uniform phase progression without changing $\omega$. Phase
coherence is thus a property of the recurrence as a whole, an oscillatory transition plus the
input-dependent gate, and its contribution is what the $\omega{=}0$ ablation measures.

\begin{table}[t]
\centering
\small
\setlength{\tabcolsep}{3pt}
\begin{tabular}{lccc}
\toprule
 & Real ($N{=}8$)  & Real ($N{=}16$) & Complex \\
\midrule
Transition $A_i$  & $-\exp(a_i)$ & $-\exp(a_i)$ & $-\exp(a_i){+}j\,\omega_i$ \\
State size $N$          & $8$    & $16$      & $8$ \\
Real state DOFs         & $8$    & $16$      & $16$ \\
Phase rotation         & no     & no        & yes \\
Parameters             & $7.18$M & $7.28$M  & $7.18$M \\
\bottomrule
\end{tabular}
\caption{\textbf{Rotation on/off at matched cost.} Freezing $\omega{=}0$ disables the phase rotation but changes nothing else.}
\label{tab:razor_arch}
\end{table}

\subsection{Isolating the rotation}
\label{sec:razor}

To attribute the effect of the complex transition, we compare it against the identical recurrence with the rotation switched off: $\omega_i$ frozen to $0$, so \eqref{eq:complex_Abar} collapses to pure decay.

The real control with $N{=}8$ shares the architecture, tokenizer, training recipe, and parameter count of the complex model, so the only change is whether the state can rotate, and any difference is attributable to the rotation rather than to capacity, optimization, or the front-end. Its state, however, carries half the real degrees of freedom of the complex one, $8$ against $16$. We therefore add a second real control with $N{=}16$, which matches the $16$ real state DOFs at slightly more parameters than either (\tabref{tab:razor_arch}). Together the two controls separate where fidelity comes from: the phase-coherent recurrence, the state degrees of freedom, or both.



\section{Experiments}
\label{sec:experiments}

\subsection{Dataset and implementation}
\label{sec:dataset}
\paragraph{Dataset.} We evaluate on MITO/mmNorm~\cite{dodds_mito, dodds_mmnorm}: a millimeter-wave radar on a robotic arm sweeps a planar aperture over everyday objects sealed inside a cardboard box (NLOS). The input is the stream of raw per-aperture complex measurements; the ground truth is calibrated RGB-D depth projected into the scene grid as the thin visible-surface shell the network predicts.

\paragraph{Protocol.} The $44$ evaluation objects are all included in MITO/mmNorm dataset with both a raw NLOS recording and a camera ground truth. We train and evaluate object-held-out with a $5$-fold split over object identities, stratified by object category, so every object is scored exactly once while unseen; splits are instance-disjoint and no synthetic data is used. Training uses AdamW (lr $2{\times}10^{-3}$, cosine annealing) for $80$ epochs with the anytime loss of \secref{sec:training} at all $K{=}13$ aperture checkpoints, no model selection, and $5$ random seeds. We score against the visible surface, the front the radar observes, for all objects, and against the full mesh including the unseen back for the $31$ objects with a reliably alignable mesh; compute latency is measured on a single A100 GPU in the anytime-inference sense~\cite{huang_msdnet}.

\subsection{Baselines and metrics}
\label{sec:baselines}
We compare against \textbf{BPA}~\cite{desai_bpa, moreira_sar}, the analytic backprojection, as our GPU reimplementation that recomputes the voxel grid for every aperture prefix; \textbf{mmNorm}~\cite{dodds_mmnorm}, the optimization-based prior state of the art for surface reconstruction on this data, run from the authors' released code; \textbf{R-MAP}~\cite{rmap}, a learned point-cloud completion network based on AdaPoinTr~\cite{adapointr}, retrained on our splits; and \textbf{Wave-Former}~\cite{dodds_waveformer}, the synthetic-trained prior state of the art for occluded-object reconstruction, which has no public implementation, so we quote its paper numbers and exclude it from timing. \textbf{real-SSM} is our $\omega{=}0$ control with identical architecture and parameter count. For fairness we report mmNorm's frozen $3$D metric unchanged: F-score, precision, and recall at a $1.5\,$cm tolerance, together with symmetric Chamfer distance (CD)~\cite{fan_psgn}.

\subsection{Reconstruction quality and agility}
\label{sec:recon}
\tabref{tab:main} reports surface quality, agility, and model cost over the $44$ NLOS objects. Two operating points anchor the comparison: the aperture needed to reach a fixed $F{\geq}0.6$, the best F-score classical BPA attains even with the full aperture, and the saturation aperture, the smallest measured prefix at which a method reaches $90\%$ of its own full-aperture F-score. Quality and compute latency are reported at each method's saturation aperture, so every number in \tabref{tab:main} is read jointly with the aperture and latency that produce it. R-MAP is a full-$3$D completion network rather than a surface reconstructor; we list it mainly to compare parameters, compute, and latency.

\begin{table*}[t]
\centering\small
\setlength{\tabcolsep}{6pt}
\begin{tabular}{l cccc c c c c c c}
\toprule
Method & F$\,\uparrow$ & P$\,\uparrow$ & R$\,\uparrow$ & CD$\,\downarrow$ & $p_F$ vs ours & Params & GMACs & Sat.\ Ap. & Ap.\ to $F{\geq}0.6$ & Latency \\
\midrule
BPA~\cite{desai_bpa}       & 0.54 & 0.48 & 0.68 & 2.06 & $0.025$ & $-$ & $-$ & $15\%$ & $100\%$            & $2.06\,$s \\ 
mmNorm~\cite{dodds_mmnorm} & \textbf{0.73} & \textbf{0.94} & 0.64 & 1.17 & $0.43$ & $-$ & $-$ & $100\%$ & $50\%$ & $14\,$min \\
real-SSM ($N=8$)             & 0.63 & 0.62 & 0.74 & 1.26 & $7{\times}10^{-8}$ & $7.2$M & $5.5$ & $2\%$ & $1\%$             & $3.3\,$ms \\ 
real-SSM ($N=16$)            & 0.67 & 0.66 & 0.75 & 1.25 & $5{\times}10^{-6}$ & $7.3$M & $5.6$ & $2\%$ & $1\%$             & $3.3\,$ms \\ 
complex-SSM (ours)         & 0.70 & 0.69 & \textbf{0.78} & 1.21 & $-$ & \textbf{7.2}M & \textbf{5.5} & \textbf{2\%} & \textbf{1\%}      & \textbf{3.3\,ms} \\ 
\midrule

\multicolumn{11}{l}{\textit{(full-3D completion baseline)}} \\
R-MAP~\cite{rmap}          & 0.73 & 0.71 & 0.79 & 1.08 & $0.10$ & $32.5$M & $15.1$ & $100\%$ & $100\%$           & $2.1\,$s \\ 
\bottomrule
\end{tabular}
\caption{\textbf{Surface reconstruction and agility} ($44$ objects, visible GT, CD in cm, averaged over $5$ training seeds). Quality columns and compute latency are reported at each method's saturation aperture, the smallest measured prefix reaching $90\%$ of its own full-aperture F-score. Aperture to $F{\geq}0.6$ is the smallest measured prefix reaching the absolute $0.6$ level, BPA's full-aperture ceiling, with $1\%$ the smallest checkpoint and mmNorm estimated on the subset its per-prefix pipeline covers. Latency excludes acquisition (see \tabref{tab:latency}).
}
\label{tab:main}
\end{table*}

\subsubsection{Quality}

\begin{figure}
\centering
\includegraphics[width=85mm]{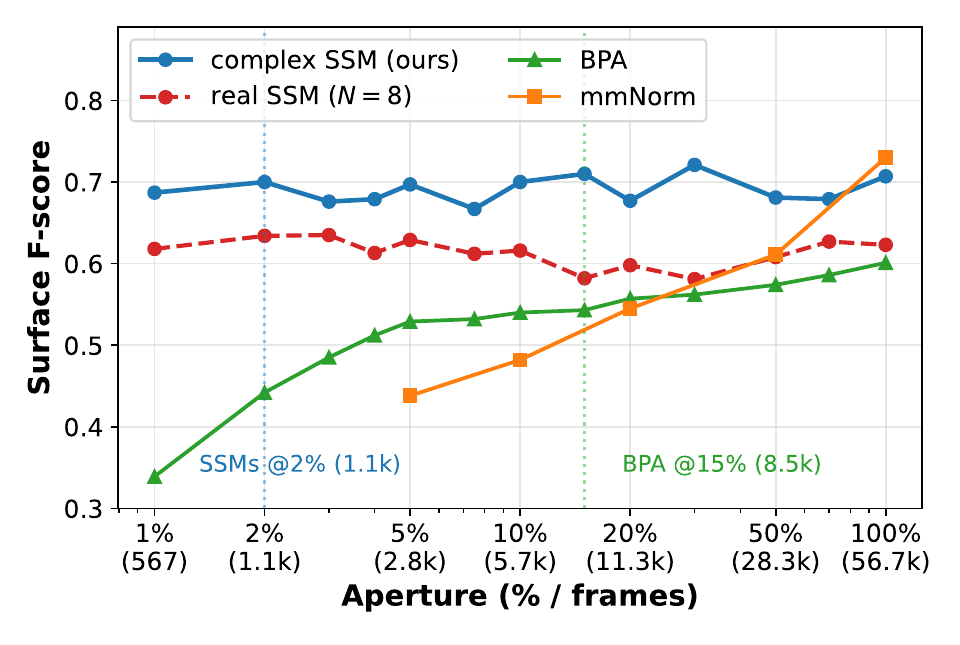}
\caption{\textbf{Anytime quality vs aperture.} Both the complex and the real SSM saturate within $2\%$ of the aperture, so agility is a property of the SSM formulation, and the complex transition supplies the fidelity gap above the real SSM.} 

\label{fig:aperture}
\end{figure}

\begin{figure*}
\centering
\includegraphics[width=165mm]{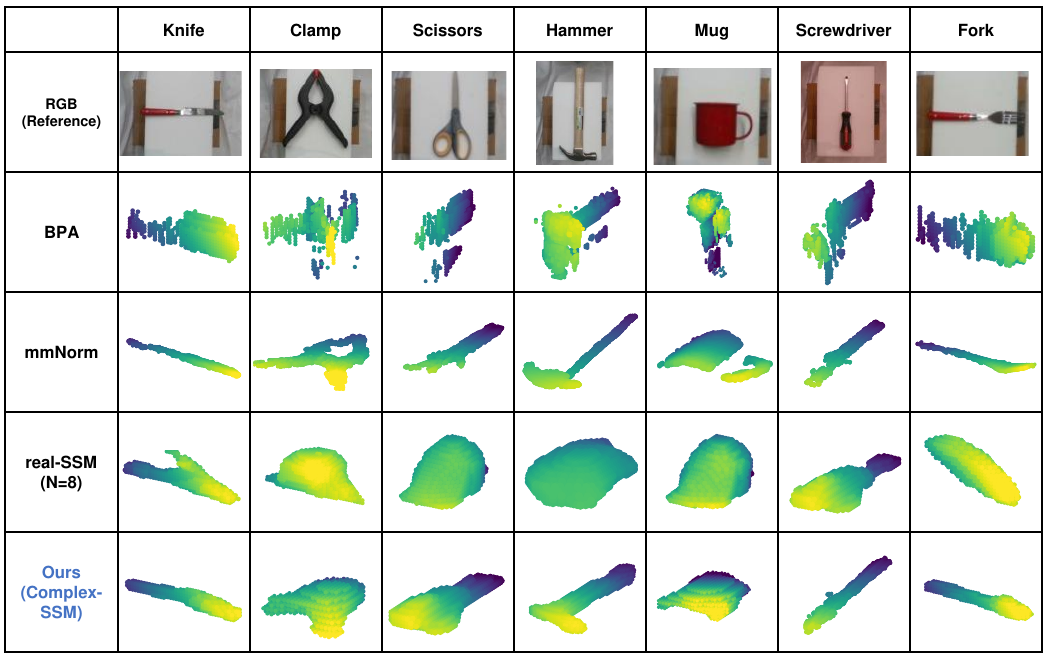}
\caption{\textbf{Qualitative NLOS reconstructions} (real and complex SSM decoded at the saturation aperture, BPA and mmNorm decoded at the full aperture). Each object is captured inside a box (the RGB photo is shown only as a visual reference). Compared with the real-valued SSM, our complex-valued SSM traces the object surface more faithfully.}

\label{fig:gallery}
\end{figure*}

As \tabref{tab:main} shows, preserving the measurement phase lifts the F-score from $0.63$ (real-SSM, $N{=}8$) and $0.67$ (real-SSM, $N{=}16$) to $0.70$ for the complex SSM. Since the $N{=}16$ control matches the complex state's degrees of freedom with slightly more parameters, the gain is attributable to the complex-valued transition itself rather than to added capacity; the phase-coherence ablation of \secref{sec:abl_phase} probes this directly. mmNorm and R-MAP reach somewhat higher F-scores but require the full aperture, through offline optimization and the full back-projected cloud respectively. 
\figref{fig:aperture} makes the trade-off explicit: both the complex and the real-SSM are flat and high from 1\% of the aperture. The precision/recall columns expose distinct failure modes: mmNorm is precise but incomplete ($0.94$/$0.64$), BPA the reverse ($0.48$/$0.68$), while the complex SSM is balanced ($0.69$/$0.78$) and within $0.04\,$cm of mmNorm on Chamfer. \figref{fig:gallery} shows this qualitatively: the complex SSM traces the surface where the real SSM blurs.

\paragraph{Is the complex-valued gain significant?} Because per-object difficulty dominates the spread of F-scores (roughly $0.4$--$0.8$), we test per-object paired differences~\cite{student1908, wilcoxon1945}, in which the shared difficulty term cancels: the $p_F$ column of \tabref{tab:main} is the Wilcoxon signed-rank $p$-value between each baseline and ours over the $44$ objects, with per-object scores averaged over the $5$ seeds. 

\subsubsection{End-to-end latency and anytime inference}
\label{sec:agility}
Agility is the other half of the contribution: a usable reconstruction from as few frames, and as little time as possible. Throughout, an aperture fraction is a contiguous prefix of the acquisition trajectory, the robot arm's actual scan order in the mmNorm dataset, not a uniform subsample of the $[0,\pi]$ angular domain; we report quality as a function of this streaming prefix.

\paragraph{End-to-end time, decomposed.} A method's time-to-reconstruction has two parts: physical acquisition of the frames it consumes, and computation. The dataset's raw capture timestamps put the full $57$k-frame planar scan at $1980 \pm 275\,$s (about $33$\,min, $28.8$ frames/s, measured over all $44$ NLOS scans), so acquisition, not computation, dominates every method's end-to-end time, and consuming fewer frames translates directly into a proportionally earlier result. \tabref{tab:latency} decomposes the end-to-end time at each method's saturation aperture. Ours at $2\%$ needs $39.7\,$s of acquisition and $3.3\,$ms of computation: tokenizing and binning the $1.1$k-frame prefix ($0.6\,$ms), the sequential SSM update over its bins ($2.1\,$ms), and one readout decode ($0.6\,$ms).

\begin{table}
\centering\small
\setlength{\tabcolsep}{3pt}
\begin{tabular}{l r rr r}
\toprule
Method (F-score) & Acq. & Process & Decode & Total E2E \\
\midrule
Ours @ $2\%$ ($0.70$)      & $39.7$\,s   & $2.7$\,ms  & $0.6$\,ms & $\mathbf{40}$\,\textbf{s} \\
BPA @ $15\%$ ($0.54$)   & $297$\,s & \multicolumn{2}{c}{$2.06$\,s} & $5$\,min \\
mmNorm @ $100\%$ ($0.73$)   & $1980$\,s & \multicolumn{2}{c}{$850$\,s} & $47.2$\,min \\
\bottomrule
\end{tabular}
\caption{\textbf{End-to-end latency decomposition.} Acquisition dominates, so the frame reduction becomes an end-to-end speedup.}
\label{tab:latency}
\end{table}



\subsection{Ablations}
\label{sec:ablation}

\subsubsection{Phase coherence}
\label{sec:abl_phase}
A complex transition could help either because it integrates the measurement phase coherently across the aperture, or merely because complex parameters are more expressive~\cite{ranmilo_complex}. To separate these, we retrain variants on inputs whose cross-frame phase coherence is destroyed: each frame's measurement is multiplied by a random phase, leaving magnitudes and the transition $\omega$ untouched. With the rotation machinery identical and only the input phase changed, the complex advantage collapses ($0.70 \to 0.64$, level with the scrambled real models, \tabref{tab:scramble}): the gain requires coherent input phase, i.e., it comes from coherent phase integration, not from expressivity alone. 
\begin{table}[t]
\centering\small
\begin{tabular}{l ccc}
\toprule
 & Complex-SSM & real-SSM & real-SSM \\
Method & (Ours) & ($N{=}16$) & ($N{=}8$) \\
\midrule
Coherent & 0.70 & 0.67 & 0.63  \\
Phase-scrambled  & 0.64 & 0.64 & 0.62 \\
\bottomrule
\end{tabular}
\caption{\textbf{Phase-coherence ablation} (full aperture, $44$ objects, visible GT). Scrambling erases the complex-over-real F-score gain, indicating that the advantage comes from coherent phase integration rather than expressivity alone. 
}
\label{tab:scramble}
\end{table}

\begin{table}[t]
\centering\small
\begin{tabular}{l cccc}
\toprule
Size & BPA~\cite{desai_bpa} & real-SSM & complex & mmNorm~\cite{dodds_mmnorm} \\
\midrule
Small   & 0.52/2.7 & 0.69/0.9 & \textbf{0.78}/\textbf{0.8} & 0.62/1.6 \\
Medium  & 0.61/2.0 & 0.69/1.1 & 0.75/1.2 & \textbf{0.80}/\textbf{1.0} \\
Large  & 0.67/1.5 & 0.54/1.9 & 0.60/1.8 & \textbf{0.80}/\textbf{0.9} \\
\bottomrule
\end{tabular}
\caption{\textbf{Visible F$_1$/CD by object size} (full aperture, $44$ objects, visible GT). The SSM leads on small objects, mmNorm on large. 
}
\label{tab:size}
\vspace{-0.3cm}
\end{table}

\subsubsection{Object size}
\label{sec:size}
\tabref{tab:size} breaks the results into terciles of physical extent: the complex SSM is strongest on small objects ($0.78$ F-score) while mmNorm dominates on large ones ($0.80$). The driver is recall, since at the $1.5\,$cm tolerance the F-score rewards coverage. A small object returns few specular reflections, so mmNorm's per-point normal optimization recovers only a handful of confident patches, while the SSM's learned prior fills the whole object. On large objects the effect reverses: the object outgrows the finite SSM state, a bottleneck mmNorm's per-point optimization does not have.

\subsection{3D reconstruction}
\label{sec:full3d}
For completeness we also test full-$3$D completion, the setting of R-MAP~\cite{rmap} and Wave-Former~\cite{dodds_waveformer}: we align each object's CAD mesh to its visible surface with ICP~\cite{besl_icp} and score the $31$ of $44$ reliably alignable objects against the complete mesh, including the unseen back (\tabref{tab:full3d}). R-MAP, completion-specialized, leads as expected; mmNorm stays precise but cannot complete the back (recall $0.41$); our streaming SSMs are competitive ($0.70$ F-score) without targeting completion. The visible-surface phase advantage does not carry to the unseen back, where complex and real tie: no measured phase constrains a surface the radar never sees, so completion falls to the shared learned prior.

\begin{table}[t]
\centering\small
\begin{tabular}{l cccc}
\toprule
Method & F$\,\uparrow$ & P$\,\uparrow$ & R$\,\uparrow$ & CD$\,\downarrow$ \\
\midrule
BPA~\cite{desai_bpa}            & 0.63 & 0.64 & 0.66 & 1.87 \\
mmNorm~\cite{dodds_mmnorm}      & 0.54 & \textbf{0.95} & 0.41 & 1.62 \\
R-MAP~\cite{rmap}   & \textbf{0.72} & 0.73 & \textbf{0.77} & \textbf{1.07} \\
real-SSM ($N=8$)                      & 0.70 & 0.71 & 0.76 & 1.15 \\
complex-SSM (ours)              & 0.70 & 0.78 & 0.68 & 1.20 \\
\midrule
\multicolumn{5}{l}{reported, different protocol:} \\
Wave-Former$^\dagger$ ~\cite{dodds_waveformer}          & 0.75 & 0.85 & 0.72 & 0.069 (norm.) \\
\bottomrule
\end{tabular}
\caption{\textbf{Full $3$D reconstruction} vs.\ the complete mesh including the unseen back ($31$
objects, CD in cm; all methods at the full aperture).
$^\dagger$Wave-Former reported on its own protocol ($61$ objects, scale-normalised CD, roughly
cm$/15$); reference only, not directly comparable.}
\label{tab:full3d}
\vspace{-0.1cm}
\end{table}

\section{Conclusion and future work}
\label{sec:conclusion}

We reframed non-line-of-sight radar imaging around agility: how quickly and from how few
measurements a useful answer can be produced, rather than the most detailed final one. Our
complex-valued selective state-space model, whose transition $A=-\exp(a)+j\omega$ factors into a learned decay
and a phase rotation, carries the measurement phase coherently across frames in a causal,
constant-time recurrence. On $44$ real occluded objects it yields a usable surface from $2\%$ of the aperture in milliseconds of computation, cutting end-to-end time-to-reconstruction by 7$\times$ over back-projection at its saturation point and 70$\times$ over the optimization-based state of the art, while reaching surface quality with no statistically detectable difference from that offline state of the art. 

\paragraph{Limitations and future work.} The finite recurrent state caps representable detail, so quality saturates within a few percent of the aperture and, unlike back-projection, does not improve with more measurements. Also we reconstruct the observed geometry not the full unobserved shape, for
which dedicated synthetic-trained completion remains the offline state of the
art. Our benchmark is a single radar on a planar robot-arm trajectory imaging single objects behind
cardboard, and claims should be read at that scope; transfer to field conditions such as rubble or
walls is untested. Larger or hybrid states, a completion-oriented target, and a recognition head are natural next steps, as is evaluation across more sensors and cluttered multi-object scenes.

\newpage
{
    \small
    \bibliographystyle{ieeenat_fullname}
    \bibliography{main}
}

\newpage

\end{document}